\documentclass[conference]{IEEEtran}
\usepackage[T1]{fontenc}
\usepackage{times}
\usepackage[numbers]{natbib}
\usepackage{amsmath,amssymb,graphicx,booktabs}
\usepackage{stfloats}
\usepackage[bookmarks=true,hidelinks]{hyperref}

\hypersetup{
  pdfauthor={Dian Zhou, Yipeng Tang},
  pdftitle={EventVLA: Where Actions Meet the World},
  pdfsubject={},
  pdfkeywords={EventVLA, Vision-Language-Action Models, Robot Manipulation, Gripper Events, Auxiliary Supervision}
}

\begin{document}

\title{EventVLA: Where Actions Meet the World}
\author{%
  \href{992036821@qq.com}{Dian Zhou}
  \quad Yipeng Tang%
}
\maketitle

\begin{abstract}
Continuous vision-language-action (VLA) policies have scaled imitation learning to large manipulation datasets, yet training them solely on short-horizon action chunks spends most supervision on repetitive free-space transit rather than physical contact. In practice, a manipulation episode is organized around a small sequence of discrete spatial interactions: reaching a 3D point and closing or opening the gripper to grasp, place, insert, or fasten, while intermediate frames simply connect one endpoint to the next. We introduce \textbf{EventVLA}, which brings these gripper transitions directly into continuous VLA training as auxiliary spatial targets. For each arm independently, EventVLA identifies the next demonstrated gripper event and trains a lightweight head ($528\text{k}$ parameters, $0.023\%$ of the policy, zero added prefix tokens) to predict its world-frame 3D tool-center-point (TCP) position from the shared multimodal prefix. The flow-matching action expert is left unchanged, and the auxiliary branch is removed at inference for zero deployment overhead. Across 14 controlled configurations on 9 RoboDojo bimanual task categories (approximately 18,900 primary rollouts), EventVLA ($G$--next--mask) reaches 31.73 macro task score and 23.47\% binary success rate (32.34 and 23.77\% on an independent re-evaluation). It outperforms unmodified $\pi_{0.5}$ (29.44 / 22.52\%) in 7 of 9 categories and fixed-offset $t{+}50$ TCP supervision (29.99 / 22.01\%) in 7 of 9 categories, while an event-aligned dense DINOv2 baseline drops to 19.54 under the tested setup. Full-dataset analyses of the detected gripper events show why three target-selection choices matter: searching past the 50-step action horizon, masking post-interaction tails, and anchoring events at settling endpoints rather than motion onsets.\textbf{Project page:} \url{https://augwrite.github.io/EventVLA/}
\end{abstract}

\IEEEpeerreviewmaketitle

\section{Introduction}
\label{sec:intro}

Vision-language-action (VLA) policies generate continuous robot control by predicting short action chunks from multi-view RGB images, language instructions, and proprioception \citep{black2024pi0,kim2024openvla,physical2025pi05,zhao2023act,chi2023diffusion}. Although chunked imitation produces smooth local trajectories, most frames in a manipulation demonstration consist of free-space approach, transport, and return-to-home motion. Spreading supervision uniformly across these dense transit steps encourages policies to fit local kinematic inertia while leaving the eventual contact site, where the gripper actually closes or opens, implicit.

\begin{figure*}[b]
\centering
\includegraphics[width=0.90\textwidth]{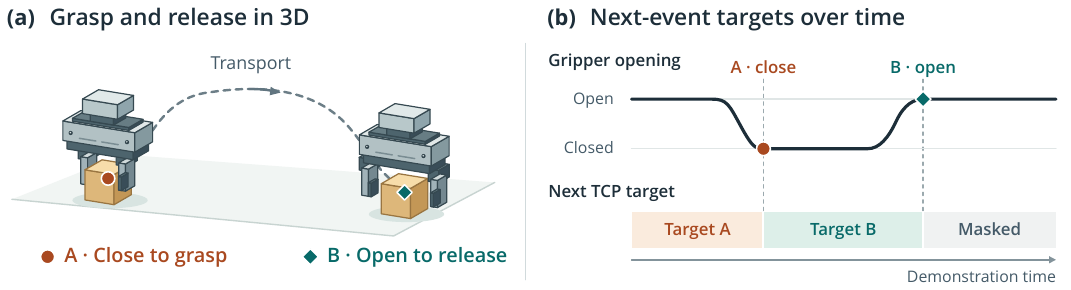}
\caption{\textbf{Gripper events define the spatial skeleton of manipulation.} Reaching and closing at $A$, then transporting and opening at $B$, anchors consecutive transit observations to discrete 3D interaction targets. EventVLA supervises the shared multimodal prefix on these upcoming event locations while keeping the continuous action objective intact.}
\label{fig:concept}
\vspace{-4pt}
\end{figure*}

Looked at physically, manipulation is much more structured: an episode consists of reaching a short sequence of task-critical 3D locations and actuating the gripper---closing at $A$ to grasp, then opening at $B$ to place, pour, insert, or fasten (Figure~\ref{fig:concept}). The continuous motion between transitions exists to carry the end effector from one endpoint to the next. Gripper transitions are therefore not an arbitrary downsampling trick; they expose the physical skeleton of a task directly from recorded proprioception, marking \emph{where actions meet the world}.

\begin{figure*}[t]
\centering
\includegraphics[width=0.86\textwidth]{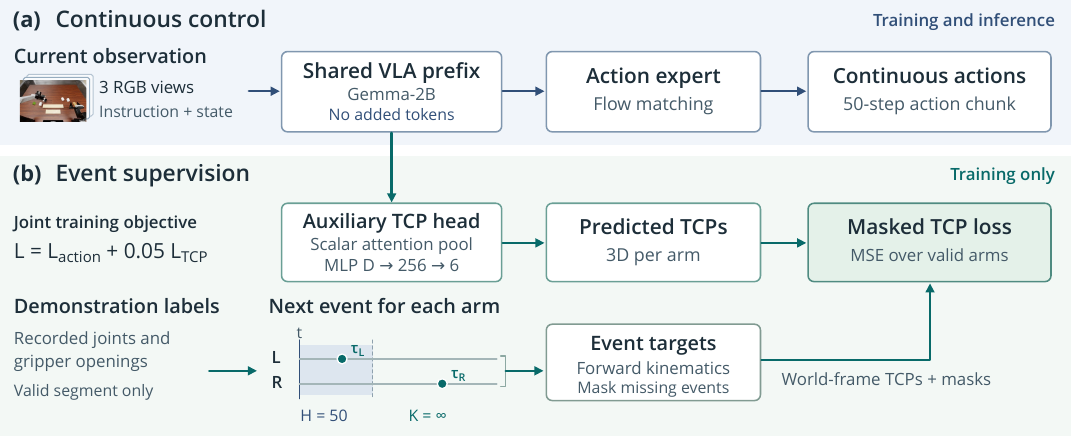}
\caption{\textbf{EventVLA architecture and training-only event supervision.} The policy path (blue) encodes multi-view RGB, language, and proprioception into a shared VLA prefix for the flow-matching action expert. During training only (green), per-arm gripper event lookup and forward kinematics supply 3D targets $(p_{\tau_L}^L, p_{\tau_R}^R)$ supervised via masked scalar attention pooling and a $D{\to}256{\to}6$ MLP ($\lambda{=}0.05$). No prefix tokens are added, causal masking blocks action-suffix leakage, and inference executes only the unmodified blue path.}
\label{fig:architecture}
\vspace{-5pt}
\end{figure*}

We use this observation to build \textbf{EventVLA}, a training-time spatial supervision objective for continuous VLA policies that preserves continuous dexterity and leaves deployment unchanged (Figure~\ref{fig:architecture}). For the left and right arms independently, EventVLA scans forward within the valid demonstration segment to find the next gripper transition and computes its calibrated world-frame 3D TCP position via forward kinematics. A learned scalar attention pooler and a $D{\to}256{\to}6$ MLP predict both arms' upcoming interaction coordinates directly from existing multimodal prefix tokens. No extra prefix tokens are inserted, the flow-matching action expert is untouched, and the auxiliary head is discarded at test time. Across nine RoboDojo bimanual manipulation categories, EventVLA raises macro-averaged task score by 2.29 points and binary success rate by 0.95 percentage points over unmodified $\pi_{0.5}$ at zero inference cost.

Our main contributions are as follows:

\begin{enumerate}
    \item \textbf{Zero-overhead spatial supervision from gripper events.}
    EventVLA extracts per-arm next-event 3D TCP targets directly from demonstration kinematics and regresses them from existing VLA prefix tokens using a $528\text{k}$-parameter training-only head, requiring no extra tokens, no external labels, and no changes to deployment.

    \item \textbf{Controlled evaluation across continuous manipulation tasks.}
    Across 9 RoboDojo bimanual categories, EventVLA improves macro task score by 2.29 points and strict binary success rate by 0.95 percentage points over unmodified $\pi_{0.5}$ (and by 1.74 points and 1.46 percentage points over fixed-offset $t{+}50$ TCP supervision). Across 14 primary configurations, independent re-evaluations, and dense visual controls, we benchmark event-aligned targets against clock-based offsets and dense DINOv2 feature prediction.

    \item \textbf{Empirical breakdown of event target selection.}
    Combining closed-loop ablations with full-dataset analyses of the detected gripper events, we isolate how three design choices govern performance: (i) 40.9\% of event-bearing queries look past the 50-step action horizon, and replacing fixed placeholders with distant genuine events at identical 83.6\% supervision coverage adds 2.85 task-score points; (ii) masking post-interaction tails avoids supervising idle return-to-home withdrawals and performs best overall, though task-specific exceptions exist; and (iii) anchoring at settling endpoints outperforms gripper onsets because shifting anchors earlier strips 9.4\% of supervised transition frames of their active event target.
\end{enumerate}

\section{Related Work}
\label{sec:related}

\textbf{Keyframe and 3D spatial action policies.} Sparse gripper transitions form the basis of keyframe policies such as Transporter Networks \citep{zeng2020transporter}, C2F-ARM \citep{james2021c2f}, PerAct \citep{shridhar2022peract}, RVT \citep{goyal2023rvt}, and RVT-2 \citep{goyal2024rvt2}, while 3D Diffuser Actor \citep{ke2024diffuser} and 3D FlowMatch Actor \citep{gkanatsios2025flowmatch} pair 3D scene representations with generative trajectory heads. Rather than relying on motion-planned keyframes or 3D sensor inputs at test time, EventVLA keeps a standard RGB-only continuous VLA deployment interface and uses kinematic 3D event positions purely to ground the shared representation during training.

\textbf{Continuous VLAs and auxiliary future prediction.} Diffusion Policy \citep{chi2023diffusion}, ACT \citep{zhao2023act}, and OpenVLA \citep{kim2024openvla} formulate visuomotor control via diffusion, action chunking, or autoregressive tokenization, while $\pi_0$ \citep{black2024pi0} and $\pi_{0.5}$ \citep{physical2025pi05} generate continuous chunks with flow matching \citep{lipman2022flow}. All of these primarily supervise action execution over short local windows. Methods such as UVD \citep{zhang2023uvd} and GR-1 \citep{wu2023gr1} inject longer-horizon signal through visual subgoals or future video prediction, yet regressing dense visual tokens or DINOv2 features \citep{oquab2024dinov2} commits capacity to appearance and background variation. EventVLA instead supervises a compact 6D bimanual event coordinate directly from existing prefix tokens, derived automatically from recorded proprioception and discarded at deployment.

\section{EventVLA}
\label{sec:method}

EventVLA pairs a Gemma-2B backbone with a 300M-parameter flow-matching action expert for continuous control (Figure~\ref{fig:architecture}). At timestep $t$, the Gemma-2B backbone encodes the current observation $o_t = (I_t^{1:V}, \ell, q_t)$ (comprising $V$ RGB camera views, a language instruction $\ell$, and raw bimanual proprioception $q_t$) into a shared multimodal prefix ($D{=}2048$), which conditions the flow-matching action expert to generate the continuous action chunk $A_t = (a_t, \dots, a_{t+H-1})$ of horizon $H{=}50$. During training only, a lightweight spatial auxiliary head reads directly from this shared prefix to predict each arm's next 3D gripper-event TCP, leaving the action expert and inference pipeline unchanged.

\subsection{Per-Arm Gripper-Event Targets}
For each arm $a \in \{L, R\}$, forward kinematics on the unnormalized recorded joint state $q_t$ gives its calibrated world-frame TCP position at the \texttt{grasp\_145mm} tool point:
\begin{equation}
  p_t^a = \operatorname{FK}_a(q_t) \in \mathbb{R}^3.
  \label{eq:fk}
\end{equation}
End-effector orientation, gripper actuation, and smooth joint motion remain supervised by the primary flow-matching action objective; the auxiliary branch focuses strictly on where the next contact event occurs in 3D.

\begin{figure*}[t]
\centering
\includegraphics[width=0.88\textwidth]{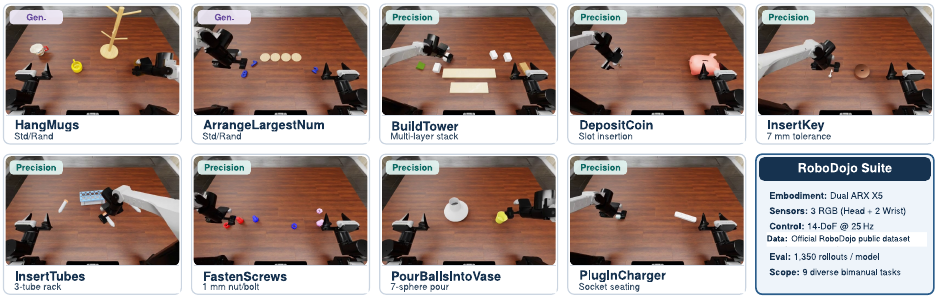}
\caption{\textbf{The nine RoboDojo bimanual manipulation categories.} Our evaluation spans two spatial generalization categories (\texttt{HangMugs}, \texttt{ArrangeLargestNumber}, standard and randomized variants) and seven precision manipulation categories (\texttt{BuildTower}, \texttt{DepositCoin}, \texttt{InsertKey}, \texttt{InsertTubes}, \texttt{FastenScrews}, \texttt{PourBallsIntoVase}, \texttt{PlugInCharger}) on dual 6-DoF ARX X5 arms (1,350 rollouts per model).}
\label{fig:tasks}
\vspace{-5pt}
\end{figure*}

Let $\mathcal{E}_a$ be the set of offline-detected event frame indices for arm $a$, and let $\mathcal{V}(t)$ denote the maximal valid contiguous segment containing $t$ within the same data source, episode, and task (with strictly increasing indices and timestamps). Given a search horizon $K \in \mathbb{N} \cup \{\infty\}$, EventVLA selects the earliest strictly future event independently for each arm:
\begin{align}
  \mathcal{C}_a(t; K) &= \{k \in \mathcal{E}_a \cap \mathcal{V}(t) : t < k \le t + K\}, \nonumber \\
  \tau_a(t) &= \min \mathcal{C}_a(t; K), \qquad y_t^a = p_{\tau_a(t)}^a,
  \label{eq:target}
\end{align}
setting validity mask $m_t^a = 1$ whenever $\mathcal{C}_a(t; K) \neq \emptyset$. Selecting targets per arm allows the two arms to operate asynchronously during coordinated manipulation. Setting $K{=}\infty$ (\emph{next}) decouples spatial lookahead from the action chunk horizon $H{=}50$, so every frame along a long approach or transport points to the same upcoming interaction site $p_{\tau_a}^a$.

When no future event falls within the search window ($\mathcal{C}_a(t; K) = \emptyset$), we compare two tail rules. Under \emph{mask}, we set $m_t^a = 0$ so action supervision continues uninterrupted without inventing a spatial target. Under \emph{fallback}, we substitute the fixed-offset TCP $p_{t+\Delta}^a$ ($\Delta{=}50$, i.e., 2.0~s at 25~Hz) whenever $t{+}\Delta \in \mathcal{V}(t)$, and mask otherwise. In all cases, future demonstration states serve solely as offline training labels; the policy observes only $o_t$.

\subsection{Offline Event Extraction}
Events are detected offline from raw trajectories using deterministic, task-agnostic kinematic rules shared across all arms and tasks:

\textbf{Gripper settling ($G$, primary EventVLA anchor).} Applied to unsmoothed normalized gripper openings $g_t \in [0, 1]$, a closing or opening event requires a $0.40$~s preceding motion window ($|\Delta g| \ge 0.04$, speed $\ge 0.15\text{ s}^{-1}$, deceleration $\ge 0.50\text{ s}^{-2}$, directional consistency $|\sum\Delta g| \ge 0.75\sum|\Delta g|$), followed by a $0.20$~s stable plateau (deviation $\le 0.015$, stop speed $\le 0.08\text{ s}^{-1}$) and a $0.32$~s refractory period. The event is anchored at the start of the stable plateau.

\textbf{Motion settling ($M$) and gripper onset ($S$).} For event-type ablations, a TCP-motion detector captures arm stops (travel $\ge 15$~mm, stable radius $\le 6$~mm, move/stop speeds $0.060/0.035$~m/s, deceleration $\ge 0.10\text{ m/s}^2$, and orientation/angular-speed limits of $0.06$~rad and $0.20$~rad/s), deduplicated within $0.20$~s of same-arm $G$ events ($GM = G \cup M$). For anchor-timing ablations, an onset detector $S$ identifies $0.20$~s stable intervals and backtracks directional gripper motion from a seed speed of $0.15\text{ s}^{-1}$ down to $0.04\text{ s}^{-1}$. Transitions containing sustained reversals ($\ge \max(0.04, 0.10|\Delta g|)$ lasting $\ge 0.08$~s) define compound intervals whose interiors are masked and excluded from forward lookup ($SM = S \cup M$).

\subsection{Zero-Overhead Auxiliary Head and Training Objective}
Given contextualized prefix token embeddings $z_{t,i} \in \mathbb{R}^D$ with token validity mask $v_{t,i}$ (Figure~\ref{fig:architecture}), learned scalar attention pools the existing prefix representation without inserting any extra query tokens:
\begin{equation}
  \alpha_{t,i} = \frac{v_{t,i}e^{w^\top z_{t,i}+b}}{\sum_j v_{t,j}e^{w^\top z_{t,j}+b}}, \qquad r_t = \sum_i \alpha_{t,i} z_{t,i}.
  \label{eq:pool}
\end{equation}
A two-layer SiLU MLP ($D{\to}256{\to}6$, adding $528\text{k}$ parameters at $D{=}2048$, or $0.023\%$ of the policy) maps $r_t$ to normalized 3D predictions $\hat{z}_t^a$ ($s{=}1.0$~m, $\hat{y}_t^a = s\hat{z}_t^a$). Over a minibatch $\mathcal{B}$, the auxiliary loss and joint objective are
\begin{align}
  \mathcal{L}_{\mathrm{TCP}} &= \frac{\sum_{t\in\mathcal{B}, a} m_t^a\,\frac{1}{3}\|\hat{z}_t^a - y_t^a/s\|_2^2}{\max\big(1, \sum_{t\in\mathcal{B}, a} m_t^a\big)}, \nonumber \\
  \mathcal{L} &= \mathcal{L}_{\mathrm{action}} + \lambda \mathcal{L}_{\mathrm{TCP}},
  \label{eq:loss}
\end{align}
where $\mathcal{L}_{\mathrm{action}}$ is the standard flow-matching loss \citep{black2024pi0,lipman2022flow} and $\lambda{=}0.05$. Because causal masking blocks attention from the prefix to the action suffix, $\mathcal{L}_{\mathrm{TCP}}$ shapes only the shared prefix representation; at deployment, the auxiliary branch is dropped and inference runs only the continuous control branch.

\begin{table*}[b]
\centering
\caption{Controlled comparison of auxiliary supervision configurations across 9 RoboDojo bimanual categories (60k checkpoints, 1,350 rollouts per model; 1,347 for Base). We report 9-category macro Task Score ($[0,100]$), strict Binary Success Rate (\%), and task-score deltas relative to Base ($\pi_{0.5}$) and Fixed--TCP ($t{+}50$).}
\label{tab:summary}
\scriptsize
\renewcommand{\arraystretch}{0.90}
\setlength{\tabcolsep}{4.5pt}
\begin{tabular}{@{}lcccrrrr@{}}
\toprule
\textbf{Configuration} & \textbf{Events} & \textbf{Search $K$} & \textbf{Tail} & \textbf{Score} & \textbf{SR (\%)} & $\Delta$\textbf{Base} & $\Delta$\textbf{Fixed} \\
\midrule
Base ($\pi_{0.5}$, trajectory imitation only) & --- & --- & --- & 29.44 & 22.52 & 0.00 & $-0.55$ \\
Fixed--TCP ($t{+}50$, clock-based future target) & Fixed & --- & --- & 29.99 & 22.01 & $+0.55$ & 0.00 \\
\midrule
$G$--50--mask & $G$ & 50 & Mask & 27.80 & 18.96 & $-1.64$ & $-2.19$ \\
$GM$--50--mask & $G \cup M$ & 50 & Mask & 29.44 & 21.39 & $0.00$ & $-0.55$ \\
$G$--50--fallback & $G$ & 50 & $t{+}50$ & 28.40 & 20.08 & $-1.04$ & $-1.59$ \\
$GM$--50--fallback ($\lambda{=}0.02$) & $G \cup M$ & 50 & $t{+}50$ & 29.93 & 22.52 & $+0.49$ & $-0.06$ \\
$GM$--50--fallback ($\lambda{=}0.05$) & $G \cup M$ & 50 & $t{+}50$ & 31.29 & 23.33 & $+1.85$ & $+1.30$ \\
$G$--100--fallback & $G$ & 100 & $t{+}50$ & 29.98 & 21.40 & $+0.54$ & $-0.01$ \\
$G$--next--fallback & $G$ & $\infty$ & $t{+}50$ & 31.25 & 23.42 & $+1.81$ & $+1.26$ \\
\midrule
$S$--next--mask / $S$--next--fallback & $S$ & $\infty$ & Mask / $t{+}50$ & 30.37 / 29.80 & 21.78 / 21.78 & $+0.93$ / $+0.36$ & $+0.38$ / $-0.19$ \\
$SM$--next--mask / $SM$--next--fallback & $S \cup M$ & $\infty$ & Mask / $t{+}50$ & 29.99 / 30.24 & 21.93 / 22.08 & $+0.55$ / $+0.80$ & $0.00$ / $+0.25$ \\
\midrule
\multicolumn{8}{@{}l}{\emph{Independent 1,350-rollout re-evaluations (same 60k checkpoints, unpooled)}} \\
$SM$--next--fallback [re-eval] & $S \cup M$ & $\infty$ & $t{+}50$ & 30.97 & 22.59 & $+1.53$ & $+0.98$ \\
\midrule
\multicolumn{8}{@{}l}{\emph{Target representation control: dense visual DINOv2 auxiliary baselines (64 added query tokens, 60k checkpoints)}} \\
DINO token control ($\lambda{=}0$) & --- & --- & --- & 27.79 & 19.93 & $-1.65$ & $-2.20$ \\
DINO current ($t{+}0$) / future-delta ($t{+}10$) & Fixed & --- & --- & 25.63 / 21.72 & 17.63 / 15.06 & $-3.81$ / $-7.72$ & $-4.36$ / $-8.27$ \\
Event--DINO 3-cam future ($SM$, $t{+}50$) & $S \cup M$ & $\infty$ & $t{+}50$ & 19.54 & 13.56 & $-9.90$ & $-10.45$ \\
\midrule
\textbf{EventVLA} & $\mathbf{G}$ & $\boldsymbol{\infty}$ & \textbf{Mask} & \shortstack{\textbf{31.73}\\(\textbf{32.34})} & \shortstack{\textbf{23.47}\\(\textbf{23.77})} & \shortstack{$\mathbf{+2.29}$\\($\mathbf{+2.90}$)} & \shortstack{$\mathbf{+1.74}$\\($\mathbf{+2.35}$)} \\
\bottomrule
\end{tabular}
\parbox{\textwidth}{\vspace{2pt}\scriptsize EventVLA uses $G$--next--mask. Unparenthesized values in the final row are the primary evaluation; parenthesized values are the independent 1,350-rollout re-evaluation of the same checkpoint and are not pooled. Rows combining two tail rules report values in \emph{mask / fallback} order across all metric and delta columns.}
\end{table*}

\section{Experiments}
\label{sec:experiments}

We evaluate EventVLA on nine bimanual tasks in RoboDojo to answer two primary questions before analyzing target-selection mechanics in Section~\ref{sec:analysis}: first, whether supervising the next gripper interaction improves closed-loop manipulation over pure trajectory imitation and fixed-offset spatial prediction; and second, how compact 3D event coordinates compare against dense visual feature supervision.

\subsection{Tasks and Evaluation Protocol}
\label{sec:protocol}

We choose RoboDojo tasks where spatial precision and contact timing directly determine task success (Figure~\ref{fig:tasks}). Seven precision categories (\texttt{BuildTower}, \texttt{DepositCoin}, \texttt{InsertKey}, \texttt{InsertTubes}, \texttt{FastenScrews}, \texttt{PourBallsIntoVase}, and \texttt{PlugInCharger}) test tight tolerances, insertion, pouring, and multi-stage assembly. Two spatial generalization categories (\texttt{HangMugs} and \texttt{ArrangeLargestNumber}, each with standard and randomized layouts) test multi-stage coordination under scene variation. All models are trained on the official RoboDojo demonstration data under a unified data mixture.

All experiments use dual 6-DoF ARX X5 arms with parallel grippers, three RGB cameras (head and both wrists), and 25~Hz control. Every policy starts from the same pretrained $\pi_{0.5}$ checkpoint (Gemma-2B multimodal backbone and 300M-parameter flow-matching action expert, action horizon $H{=}50$). We compare 14 primary configurations alongside dense visual supervision controls (Figure~\ref{fig:performance} plots 12 of the 14 primary runs for readability, while Table~\ref{tab:summary} reports all configurations). All primary runs share identical training hyperparameters, data normalization, and source sampling weights, trained with AdamW at batch size 256 and evaluated at the 60,000-step checkpoint using 10 flow-matching denoising steps.

We report two complementary metrics: \textbf{Task Score} ($[0, 100]$), which awards staged partial credit across sub-goals (and reduces to a binary score on \texttt{PourBallsIntoVase} and \texttt{PlugInCharger}), and \textbf{strict Binary Success Rate (SR)}, which counts a rollout as successful only upon full task completion. For categories with multiple variants, we average within each category before computing an equally weighted macro average across all nine categories:
\begin{equation}
  S_{\mathrm{macro}}
  =
  \frac{1}{9}
  \sum_{c=1}^{9}
  \left(
    \frac{1}{|V_c|}
    \sum_{v \in V_c} s_{c,v}
  \right).
  \label{eq:macro}
\end{equation}
Each configuration is evaluated over three evaluation seeds for a nominal 1,350 closed-loop rollouts (150 per category); Base completed 147 rollouts on \texttt{DepositCoin} (1,347 total).

\subsection{Event-Based Supervision vs.\ Trajectory Imitation and Fixed Offsets}
\label{sec:event_effectiveness}

\begin{figure*}[t]
\centering
\includegraphics[width=0.99\textwidth]{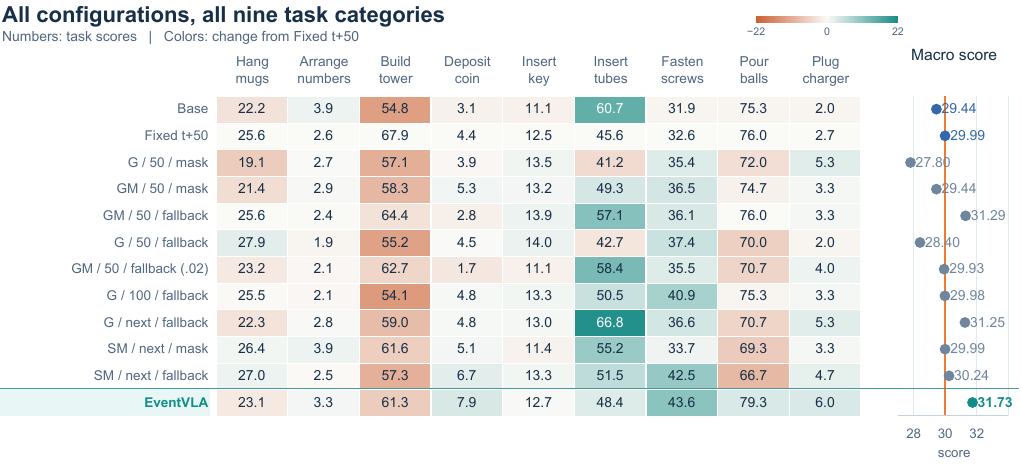}
\caption{\textbf{Per-category performance across 12 plotted configurations (of 14 primary runs) on all 9 RoboDojo categories.}
Cells show category task scores ($[0,100]$), shaded by difference relative to Fixed--TCP ($t{+}50$); the right panel shows nine-category macro scores.
EventVLA ($G$--next--mask, bottom row) achieves the highest macro score (31.73), outperforming Base (29.44) in 7 of 9 categories and Fixed--TCP (29.99) in 7 of 9 categories (and both simultaneously in 5).}
\label{fig:performance}
\vspace{-5pt}
\end{figure*}

A natural question is whether any future-position loss helps equally, or whether anchoring targets to actual physical interactions matters. We compare \textbf{Base} (action imitation alone), \textbf{Fixed--TCP} ($t{+}50$, predicting each arm's TCP at a fixed 2-second clock offset), and \textbf{EventVLA} ($G$--next--mask, predicting the next gripper-settling TCP). Aggregate metrics appear in Table~\ref{tab:summary}, with per-category scores in Figure~\ref{fig:performance}.

Simply supervising a future position does not reliably translate into full task completion. Base achieves 29.44 macro task score and 22.52\% SR. Adding a fixed $t{+}50$ TCP head nudges task score up slightly to 29.99 ($+0.55$), but strict SR drops to 22.01\% ($-0.51$ percentage points). Replacing that clock-based offset with the next gripper event lifts both metrics together: EventVLA reaches 31.73 task score and 23.47\% SR, improving over Base by $+2.29$ points and $+0.95$ percentage points, and over Fixed--TCP by $+1.74$ points and $+1.46$ percentage points.

The gap between the two spatial heads reflects a difference in target consistency. A fixed 50-frame offset lands wherever the arm happens to be two seconds later (mid-approach, mid-transport, or retracting in free space), so adjacent observations receive drifting, semantically arbitrary coordinates. Event-based targets instead map every frame of an approach or transport onto the same upcoming grasp or release point, concentrating gradient signal on task-relevant geometry.

At the category level, EventVLA beats Base in 7 of 9 categories, beats Fixed--TCP in 7 of 9 categories, and outperforms both simultaneously in 5. The strongest gains over Base appear on contact-critical precision tasks: \texttt{FastenScrews} climbs by $+11.7$ points (SR rising from 16.7\% to 22.7\%), \texttt{BuildTower} by $+6.5$, \texttt{DepositCoin} by $+4.8$, and both \texttt{PourBallsIntoVase} and \texttt{PlugInCharger} by $+4.0$. One notable exception is \texttt{InsertTubes}, where masking scores 48.4 below Base's 60.7, whereas switching to fallback reaches 66.8; we analyze this task-specific tail effect in Section~\ref{sec:tail_handling}.

To check closed-loop evaluation repeatability, we ran an independent 1,350-rollout re-evaluation of the exact same EventVLA checkpoint, obtaining 32.34 task score and 23.77\% SR ($+2.90$ points and $+1.25$ percentage points over Base). While this confirms that the gains are not an artifact of evaluation-seed noise, verifying variance across multiple training seeds remains important future work.

\subsection{Compact 3D Event Coordinates vs.\ Dense Visual Targets}
\label{sec:target_representation}

An alternative way to inject future supervision into a VLA is to predict future visual features rather than 3D end-effector coordinates. Visual targets carry rich scene context, but full-frame encodings also devote substantial capacity to background texture, lighting, and viewpoint changes that do not determine contact accuracy, and typically require appending extra query tokens to the multimodal sequence.

We test this trade-off using three DINOv2 \citep{oquab2024dinov2} auxiliary baselines alongside a structural control that appends 64 query tokens while setting the auxiliary loss weight to zero ($\lambda{=}0$). All runs are evaluated at their 60,000-step checkpoints (Table~\ref{tab:summary}), showing three consistent effects:

\begin{itemize}
    \item \textbf{Token overhead alone hurts performance.} Appending 64 query tokens with $\lambda{=}0$ drops macro task score from 29.44 (Base) to 27.79 ($-1.65$ points, SR down to 19.93\%), showing that perturbing the pretrained prefix sequence is itself costly.
    \item \textbf{Fixed-offset visual objectives degrade control further.} Supervising current-frame DINOv2 features ($t{+}0$) or future feature deltas ($t{+}10$) yields 25.63 and 21.72 task score, respectively.
    \item \textbf{Event-aligned dense features underperform compact TCPs.} Predicting three-camera DINOv2 features at event times (\texttt{Event--DINO}, using $SM$ events and $t{+}50$ fallback) falls to 19.54 score and 13.56\% SR. That is more than 10 points below the spatial TCP run with the identical event and tail rules ($SM$--next--fallback, 30.24 / 22.08\%), and 12.19 points below EventVLA.
\end{itemize}

Under these implementations and training budgets, dense visual prediction does not translate into better closed-loop control, whereas a 6D bimanual coordinate pooled directly from existing prefix tokens improves both task score and success rate. Because \texttt{Event--DINO} differs from EventVLA in its 64 added query tokens as well as its event and tail rules, the full gap cannot be attributed to target representation alone; cleanly separating representation from token overhead would require head-matched visual and spatial controls.

\section{Dissecting Event Selection: Horizon, Tails, and Anchors}
\label{sec:analysis}

Event supervision depends as much on \emph{how} targets are selected from demonstrations as on \emph{what} the auxiliary head predicts. Below, we examine three design choices (search horizon, post-interaction tail handling, and anchor timing) by pairing closed-loop ablations with full-dataset analyses of the training demonstrations and detected gripper events.

\subsection{Decoupling the Event Search Horizon from the Action Chunk}
\label{sec:search_horizon}

A key design decision is whether the spatial head should look only inside the 50-step action chunk ($K{=}50$) or scan across the entire valid segment ($K{=}\infty$). While the action expert outputs local motion over the next two seconds, knowing where an approach or transport will ultimately terminate can guide the shared prefix much earlier.

Analyzing the full training dataset under the configured sampling weights shows how frequently interactions lie beyond the local chunk: 66.058\% of frame--arm queries have a future $G$ event, yet only 39.038\% find one within 50 frames. In other words, 40.9\% of event-bearing queries look past the 50-step action horizon. Capping lookup at $K{=}50$ strips away genuine interaction targets throughout long approaches and transports.

Closed-loop evaluations mirror this gap directly. Under fallback, expanding $K$ from 50 to 100 and then to $\infty$ raises macro task score monotonically from 28.40 to 29.98 and 31.25. Under masking, removing the 50-frame cap boosts score from 27.80 to 31.73 and SR from 18.96\% to 23.47\%.

Comparing $G$--50--fallback against $G$--next--fallback directly isolates target quality from supervision quantity. Both runs supervise the exact same fraction of training queries (83.609\%), because any query without a nearby event falls back to $t{+}50$. Yet lifting $K$ from 50 to $\infty$ raises the share of genuine event targets from 46.7\% to 79.0\% and adds $+2.85$ task-score points ($+3.34$ percentage points in SR). Because total supervision coverage stays constant, the gain comes specifically from replacing arbitrary clock-based placeholders with real, more distant interaction sites.

\subsection{Masking Post-Interaction Tails}
\label{sec:tail_handling}

Once an arm completes its final grasp or release in a segment, continuous action supervision stays active, leaving the choice of either disabling the spatial loss for that arm (\emph{mask}) or falling back to a $t{+}50$ target (\emph{fallback}).

Our dataset analysis shows what those event-free frames actually contain: under unrestricted lookup ($K{=}\infty$), 74.16\% of event-free queries occur after that arm's final interaction, and 55.09\% are withdrawal motions returning toward the initial pose. Assigning a $t{+}50$ TCP to those frames treats idle retraction as another spatial goal.

In closed-loop evaluation, $G$--next--mask edges out $G$--next--fallback overall (31.73 vs.\ 31.25 score; 23.47\% vs.\ 23.42\% SR). Although the aggregate margin is modest, masking aligns cleanly with the distribution of post-interaction frames and avoids unnecessary targets. At the individual task level, however, tail handling matters strongly: on \texttt{InsertTubes}, fallback jumps to 66.8 compared with 48.4 for mask and 60.7 for Base, indicating that tasks with extended post-contact alignment or clearance phases can still benefit from continued spatial guidance. Masking is therefore our preferred global default, while phase-aware adaptive tail rules are a clear avenue for future improvement.

\subsection{Settling Endpoints vs.\ Gripper Onsets}
\label{sec:event_anchoring}

\begin{figure*}[t]
\centering
\includegraphics[width=0.89\textwidth]{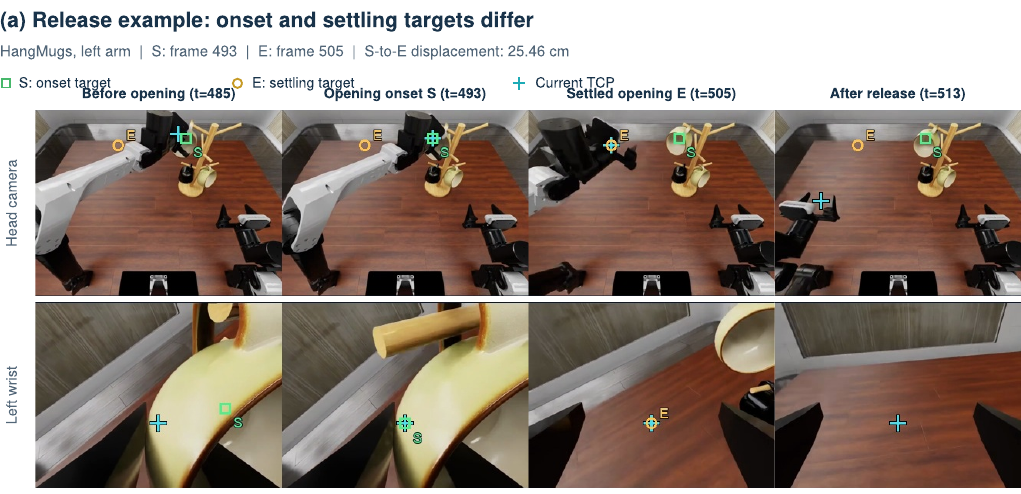}\\[1pt]
\includegraphics[width=0.95\textwidth]{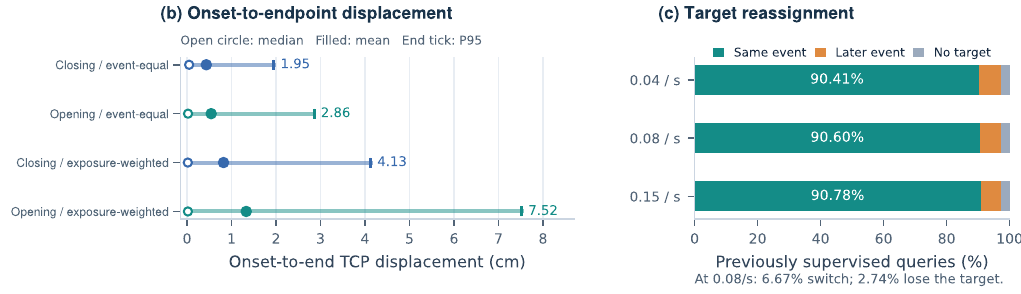}
\caption{\textbf{Visual diagnostic and dataset-wide analysis of gripper event anchors.}
\textbf{(a)} Head and left-wrist views of a \texttt{HangMugs} release comparing backtracked onset $S$ (green square, frame 493 at the mug handle) with settling endpoint $E$ (gold circle, frame 505); cyan crosses mark the current TCP, showing 25.46~cm of withdrawal drift between $S$ and $E$.
\textbf{(b)} Onset-to-endpoint TCP displacement across all detected settling events: unweighted medians stay below 0.05~cm (unweighted P95 is 1.95~cm for closing and 2.86~cm for opening), whereas exposure weighting raises P95 to 4.13~cm and 7.52~cm.
\textbf{(c)} Target reassignment when shifting anchors from $E$ to $S$: at the $0.08\text{ s}^{-1}$ onset threshold, 6.67\% of previously supervised queries switch to a later event and 2.74\% lose their target.}
\label{fig:boundary}
\vspace{-5pt}
\end{figure*}

At first glance, anchoring events at gripper motion \emph{onset} ($S$) rather than \emph{settling} ($E$) looks geometrically appealing. During some releases, the arm already begins withdrawing before the fingers finish opening, leaving the settling point displaced from the true release site (by 25.46~cm in the \texttt{HangMugs} example in Figure~\ref{fig:boundary}(a)). Yet in closed-loop evaluation, all four onset-based configurations trail $G$--next--mask, scoring 29.80--30.37 with 21.78\%--22.08\% SR versus 31.73 and 23.47\% (Table~\ref{tab:summary}). Why does moving the anchor earlier hurt performance?

A paired analysis across all detected closing and opening settling events in the training data exposes two competing effects (Figure~\ref{fig:boundary}(b)--(c)):

\begin{itemize}
    \item \textbf{Geometric drift is concentrated in the tail.} Across all events weighted equally, the median onset-to-endpoint displacement is under 0.05~cm (P95 of 1.95~cm for closing and 2.86~cm for opening). Weighting events by how many training queries they supervise, however, raises P95 to 4.13~cm for closing and 7.52~cm for opening, confirming that a minority of high-drift releases affect a non-trivial share of training frames.
    \item \textbf{Shifting anchors earlier strips active transition frames of their target.} Because Equation~\eqref{eq:target} selects only strictly future events ($k > t$), moving the anchor from $E$ back to $S$ puts the interaction into the past for every observation $t \in [S, E)$ while the gripper is actively closing or opening. Those transition frames can no longer attend to the interaction underway: at the $0.08\text{ s}^{-1}$ threshold, 6.67\% of previously supervised queries jump prematurely to a later event and 2.74\% lose spatial supervision altogether (consistent across thresholds from $0.04$ to $0.15\text{ s}^{-1}$).
\end{itemize}

Under strict future lookup, settling endpoints therefore keep observations anchored to the current interaction until gripper actuation completes. Because comparing $S$ against $E$ simultaneously changes target coordinates, query assignments, and detection rules, our results support the settling-endpoint scheme as a whole rather than isolating coordinate accuracy on its own. Separating those two factors cleanly requires a fixed-identity ablation that retains settling-time lookup and eligibility while swapping only the supervised 3D coordinates.

\section{Limitations and Conclusion}
\label{sec:conclusion}

While our evaluation covers bimanual manipulation tasks across diverse horizons and precision levels, deeper task-level understanding remains an open challenge. In particular, learning task goals grounded in event completion—so that a robot can consistently understand the same task objective across novel scenes—is a primary direction for future research.

Beyond the specific method, we hope our findings provide a broader takeaway: the ultimate goal of deploying robots into everyday households is to improve human life, and embodied AI should therefore be anchored on task completion rather than intermediate modalities. Returning to first principles to decompose the problem may ultimately guide the path toward AGI.

\clearpage
\setlength{\bibsep}{2pt}
\bibliographystyle{plainnat}
\bibliography{references}

@article{black2024pi0,
  author  = {Black, Kevin and Brown, Noah and Driess, Danny and Esmail, Adnan and Equi, Michael and Finn, Chelsea and Fusai, Niccolo and Groom, Lachy and Hausman, Karol and Ichter, Brian and Jakubczak, Szymon and Jones, Tim and Ke, Liyiming and Levine, Sergey and Li-Bell, Adrian and Mothukuri, Mohith and Nair, Suraj and Pertsch, Karl and Shi, Lucy Xiaoyang and Tanner, James and Vuong, Quan and Walling, Anna and Wang, Haohuan and Zhilinsky, Ury},
  title   = {{$\pi_0$}: A Vision-Language-Action Flow Model for General Robot Control},
  journal = {arXiv preprint arXiv:2410.24164},
  year    = {2024}
}

@inproceedings{chi2023diffusion,
  author    = {Chi, Cheng and Feng, Siyuan and Du, Yilun and Xu, Zhenjia and Cousineau, Eric and Burchfiel, Benjamin and Song, Shuran},
  title     = {Diffusion Policy: Visuomotor Policy Learning via Action Diffusion},
  booktitle = {Proceedings of Robotics: Science and Systems (RSS)},
  year      = {2023}
}

@article{gkanatsios2025flowmatch,
  author  = {Gkanatsios, Nikolaos and Xu, Jiahe and Bronars, Matthew and Mousavian, Arsalan and Ke, Tsung-Wei and Fragkiadaki, Katerina},
  title   = {{3D FlowMatch Actor}: Unified {3D} Policy for Single- and Dual-Arm Manipulation},
  journal = {arXiv preprint arXiv:2508.11002},
  year    = {2025}
}

@inproceedings{goyal2023rvt,
  author    = {Goyal, Ankit and Xu, Jie and Guo, Yijie and Blukis, Valts and Chao, Yu-Wei and Fox, Dieter},
  title     = {{RVT}: Robotic View Transformer for {3D} Object Manipulation},
  booktitle = {Conference on Robot Learning (CoRL)},
  year      = {2023}
}

@inproceedings{goyal2024rvt2,
  author    = {Goyal, Ankit and Blukis, Valts and Xu, Jie and Guo, Yijie and Chao, Yu-Wei and Fox, Dieter},
  title     = {{RVT-2}: Learning Precise Manipulation from Few Demonstrations},
  booktitle = {Robotics: Science and Systems (RSS)},
  year      = {2024}
}

@inproceedings{james2021c2f,
  author    = {James, Stephen and Wada, Kentaro and Laidlow, Tristan and Davison, Andrew J.},
  title     = {Coarse-to-Fine {Q}-Attention: Efficient Learning for Visual Robotic Manipulation via Discretisation},
  booktitle = {IEEE/CVF Conference on Computer Vision and Pattern Recognition (CVPR)},
  year      = {2022}
}

@inproceedings{ke2024diffuser,
  author    = {Ke, Tsung-Wei and Gkanatsios, Nikolaos and Fragkiadaki, Katerina},
  title     = {{3D Diffuser Actor}: Policy Diffusion with {3D} Scene Representations},
  booktitle = {Conference on Robot Learning (CoRL)},
  year      = {2024}
}

@inproceedings{kim2024openvla,
  author    = {Kim, Moo Jin and Pertsch, Karl and Karamcheti, Siddharth and Xiao, Ted and Balakrishna, Ashwin and Nair, Suraj and Rafailov, Rafael and Foster, Ethan and Lam, Grace and Sanketi, Pannag and Vuong, Quan and Kollar, Thomas and Burchfiel, Benjamin and Tedrake, Russ and Sadigh, Dorsa and Levine, Sergey and Liang, Percy and Finn, Chelsea},
  title     = {{OpenVLA}: An Open-Source Vision-Language-Action Model},
  booktitle = {Conference on Robot Learning (CoRL)},
  year      = {2024}
}

@inproceedings{lipman2022flow,
  author    = {Lipman, Yaron and Chen, Ricky T. Q. and Ben-Hamu, Heli and Nickel, Maximilian and Le, Matt},
  title     = {Flow Matching for Generative Modeling},
  booktitle = {International Conference on Learning Representations (ICLR)},
  year      = {2023}
}

@article{oquab2024dinov2,
  author  = {Oquab, Maxime and Darcet, Timoth{\'e}e and Moutakanni, Th{\'e}o and Vo, Huy V. and Szafraniec, Marc and Khalidov, Vasil and Fernandez, Pierre and Haziza, Daniel and Massa, Francisco and El-Nouby, Alaaeldin and Assran, Mido and Ballas, Nicolas and Galuba, Wojciech and Howes, Russell and Huang, Po-Yao and Li, Shang-Wen and Misra, Ishan and Rabbat, Michael and Sharma, Vasu and Synnaeve, Gabriel and Xu, Hu and J{\'e}gou, Herv{\'e} and Mairal, Julien and Labatut, Patrick and Joulin, Armand and Bojanowski, Piotr},
  title   = {{DINOv2}: Learning Robust Visual Features without Supervision},
  journal = {Transactions on Machine Learning Research (TMLR)},
  year    = {2024}
}

@article{physical2025pi05,
  author  = {{Physical Intelligence} and Black, Kevin and Brown, Noah and Darpinian, James and Dhabalia, Karan and Driess, Danny and Esmail, Adnan and Equi, Michael and Finn, Chelsea and Fusai, Niccolo and Galliker, Manuel Y. and Ghosh, Dibya and Groom, Lachy and Hausman, Karol and Ichter, Brian and Jakubczak, Szymon and Jones, Tim and Ke, Liyiming and LeBlanc, Devin and Levine, Sergey and Li-Bell, Adrian and Mothukuri, Mohith and Nair, Suraj and Pertsch, Karl and Ren, Allen Z. and Shi, Lucy Xiaoyang and Smith, Laura and Springenberg, Jost Tobias and Stachowicz, Kyle and Tanner, James and Vuong, Quan and Walke, Homer and Walling, Anna and Wang, Haohuan and Yu, Lili and Zhilinsky, Ury},
  title   = {{$\pi_{0.5}$}: A Vision-Language-Action Model with Open-World Generalization},
  journal = {arXiv preprint arXiv:2504.16054},
  year    = {2025}
}

@inproceedings{shridhar2022peract,
  author    = {Shridhar, Mohit and Manuelli, Lucas and Fox, Dieter},
  title     = {Perceiver-Actor: A Multi-Task Transformer for Robotic Manipulation},
  booktitle = {Conference on Robot Learning (CoRL)},
  year      = {2022}
}

@inproceedings{wu2023gr1,
  author    = {Wu, Hongtao and Jing, Ya and Cheang, Chilam and Chen, Guangzeng and Xu, Jiafeng and Li, Xinghang and Liu, Minghuan and Li, Hang and Kong, Tao},
  title     = {Unleashing Large-Scale Video Generative Pre-training for Visual Robot Manipulation},
  booktitle = {International Conference on Learning Representations (ICLR)},
  year      = {2024}
}

@inproceedings{zeng2020transporter,
  author    = {Zeng, Andy and Florence, Pete and Tompson, Jonathan and Welker, Stefan and Chien, Jonathan and Attarian, Maria and Armstrong, Travis and Krasin, Ivan and Duong, Dan and Wahid, Ayzaan and Sindhwani, Vikas and Lee, Johnny},
  title     = {Transporter Networks: Rearranging the Visual World for Robotic Manipulation},
  booktitle = {Conference on Robot Learning (CoRL)},
  year      = {2020}
}

@inproceedings{zhang2023uvd,
  author    = {Zhang, Zichen and Li, Yunshuang and Bastani, Osbert and Gupta, Abhishek and Jayaraman, Dinesh and Ma, Yecheng Jason and Weihs, Luca},
  title     = {Universal Visual Decomposer: Long-Horizon Manipulation Made Easy},
  booktitle = {IEEE International Conference on Robotics and Automation (ICRA)},
  year      = {2024}
}

@inproceedings{zhao2023act,
  author    = {Zhao, Tony Z. and Kumar, Vikash and Levine, Sergey and Finn, Chelsea},
  title     = {Learning Fine-Grained Bimanual Manipulation with Low-Cost Hardware},
  booktitle = {Robotics: Science and Systems (RSS)},
  year      = {2023}
}

\end{document}